\documentclass[fleqn,10pt,twocolumn]{AROB}

\title{Evaluation of Cooking Utensil Reasoning in Large Language Models}

\author{Akane Ueda, Kazushi Okamoto, Koki Karube, Kei Harada, and Atsushi Shibata }
\speaker{Akane Ueda}

\affils{Department of Informatics, Graduate School of Informatics and Engineering, \\ The University of Electro-Communications, Tokyo, Japan \\
(Tel: +81-42-443-5280; E-mail: kazushi@uec.ac.jp)\\
}
\abstract{
Large language models (LLMs) are increasingly being applied to cooking robots; however, cooking recipes contain information that is necessary for cooking but not stated explicitly, such as the utensils to be used and the intermediate states of ingredients produced in preceding steps.
However, previous studies have mainly focused on reasoning regarding ingredients, and the ability of LLMs to infer cooking utensils has not been sufficiently evaluated.
In this study, we constructed a new dataset and evaluated the baseline ability of LLMs to infer cooking utensils.
For dataset construction, we annotated 100 recipes with the vessels and tools used.
For the inference experiments, considering the hypothesis that finer inference granularity makes the task more difficult, we designed four tasks of increasingly fine granularity for both vessel and tool inference and evaluated multiple LLMs.
The task of inferring cooking utensils at the recipe level achieved the highest Macro-F1 scores of 0.905 for vessels and 0.823 for tools (GPT-5.5), and the scores did not decrease with finer granularity.
Furthermore, a comparison of recall according to whether utensils were explicitly mentioned in the steps showed that recall for implicitly mentioned utensils was lower in all tasks, with a gap of up to 0.46.
Manual inspection of the errors revealed that they included not only clear inference failures but also predictions that could serve as valid alternatives.
These findings suggest that the difficulty of cooking utensils does not depend on inference granularity, and that inferring implicit utensils remains a challenge.
However, an evaluation that allows only a single correct answer may underestimate the utensil inference ability of LLMs.
Future work will require an evaluation that accepts multiple valid answers.
}


\begin{document}

\maketitle


\section{Introduction}
Large language models (LLMs) can help robots interpret and follow complex natural-language instructions~\cite{2025_f.zeng}.
Researchers have used LLMs to transform recipes into executable action plans
for cooking robots~\cite{2023_m.sakib,2024_n.kanazawa}.
Recipes often leave intermediate products and utensils implicit because human readers can easily infer them from context and common sense.  
For example, to follow the instruction
 “Stir well,” a robot must infer what to stir, which vessel holds the mixture, and which tool to use.
Previous studies have examined the order of recipe steps, references to ingredients, and changes in ingredient states~\cite{2018_s.yagcioglu,2022_b.fang,2024_a.diallo,2025_m.toyooka}. 
However, less is known about how well LLMs can infer which utensils a recipe requires.
Improving the ability of robots to infer the cooking environment is expected to enable them to execute a sequence of cooking actions and plan their actions more efficiently by tracking the locations of the ingredients.
This gap motivates our research question (RQ).
\begin{description}
  \item[\textbf{RQ:}] How accurately can LLMs infer the required cooking vessels and tools at the recipe, step, step-product, and product-source levels?
\end{description}
We annotated 100 recipes and evaluated four LLMs separately for vessels and tools at each level.
We hypothesized that the performance would decline as granularity increased.
We also compared recall for the utensils named in the instructions with those that were left implicit.

\section{Related Work}
\subsection{Recipe Understanding}
As studies on inference over cooking recipes, Mori et al.~\cite{2014_s.mori} constructed a flow graph corpus for recipe structuring, in which labels such as ingredients, cooking actions, and utensils were annotated; however, the labels are limited to expressions that appear in the recipe text.
Pourihosseini et al.~\cite{2024_a.pourihosseini} proposed an end-to-end method that assigns labels such as foods and tools to words in the recipe text and parses the recipe into a flow graph with those words as nodes.
Yagcioglu et al.~\cite{2018_s.yagcioglu} constructed a dataset containing images of the cooking process corresponding to each step, and evaluated the ability to infer temporal order of steps at the level of the entire recipe.
Fang et al.~\cite{2022_b.fang} constructed a corpus that annotated the anaphoric relations of ingredient mentions in recipe steps, and evaluated the ability to infer the ingredients to which each mention refers.
Diallo et al.~\cite{2024_a.diallo} constructed a dataset that annotated the input and output ingredients of each cooking action, and evaluated the inference ability by having LLMs completely mask the inputs and outputs.
Toyooka et al.~\cite{2025_m.toyooka} constructed a dataset annotated with ingredient states and evaluated the inference ability of LLMs on distinct tasks defined over steps and ingredients: step reference resolution, ingredient usage prediction, and ingredient tracing.
In particular, ingredient tracing resembles our study in that it infers changes in location as cooking progresses; however, it tracks which intermediate product contains a given ingredient and does not address the cooking utensils that hold ingredients.
Thus, the inference of implicit information in recipes has mainly been evaluated for ingredients.

\subsection{Implicit Information in Robot Instructions and Action Planning}
Natural-language instructions given to robots often lack information that is obvious to humans, and their execution requires the ability to infer not only the target objects but also the execution environment~\cite{2024_j.p.toberg}.
Chen et al.~\cite{2020_h.chen} completed this missing information using the observed environment and commonsense knowledge.
Methods that translate a problem into Planning Domain Definition Language (PDDL) with an LLM and solve it with a classical planner have also been proposed~\cite{2023_b.liu}.
For recipes, Sakib et al.~\cite{2023_m.sakib} converted steps into task trees using LLMs, and Kanazawa et al.~\cite{2024_n.kanazawa} combined an LLM with PDDL to generate action plans.
In the latter, the LLM assigns to each ingredient the container holding it and the tool used to manipulate it, and transfers of ingredients between containers are represented as PDDL actions; however, incorrect utensil assignments were reported depending on how the recipe was segmented.
Furthermore, in the recipe execution benchmark of Nevens et al.~\cite{2024_j.nevens}, unspecified tools were replaced with defaults by the simulator.
Although utensil inference underlies action planning, its accuracy and validity have not yet been systematically evaluated.

Therefore, in this study, we evaluated the ability of LLMs to infer implicit cooking utensils through four tasks with different inference granularity and vessel location transitions.

\section{Experimental Design}
\subsection{Tasks}
\begin{figure*}[t]
    \centering
    \includegraphics[width=0.8\linewidth]{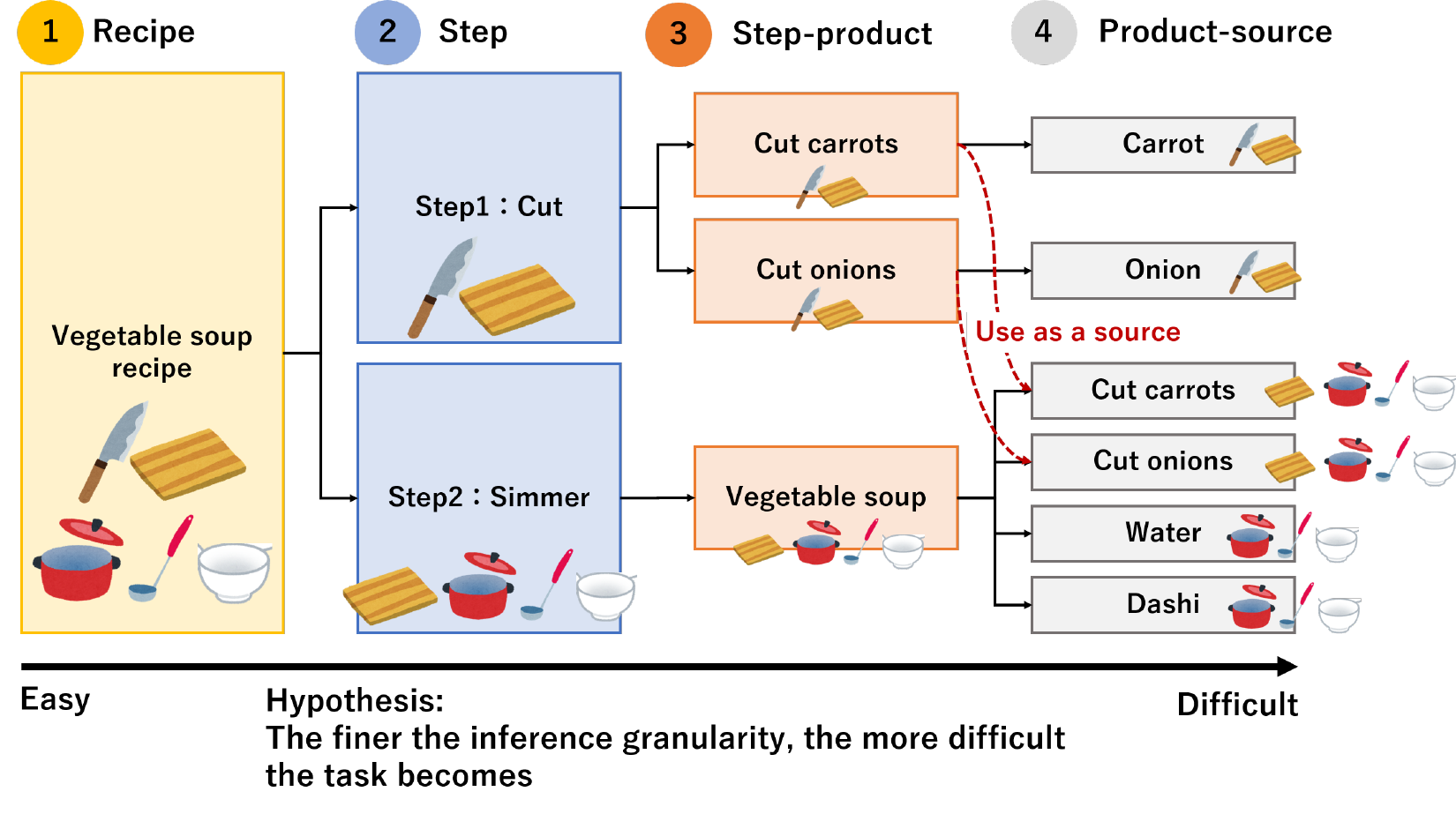}
    \caption{Four tasks to evaluate the ability of LLMs to infer cooking utensils}
    \label{fig:task}
\end{figure*}

We evaluated the vessel and tool inferences separately on four tasks ordered from coarse to fine granularity.\\
(1) \textbf{Recipe}: Select the utensils used in the recipe as a whole.\\
(2) \textbf{Step}: Select the utensils used in each step.\\
(3) \textbf{Step-product}: Select the utensils used to make the output of each step.\\
(4) \textbf{Product-source}: Select the utensils used to handle each source of a given step-product.\\
As shown in Fig.~\ref{fig:task}, the cut carrots are the output of step 1 and the input to the soup in step 2.
Step-product asks which utensils are needed for the soup, whereas Product-source asks which are needed for each input, such as the cut carrots or water.

\subsection{Models and Prompts}
The models selected utensils from the same list used for annotation.
For Product-source, they listed vessels for each source in order of use.
Only this task allowed the same vessel label to appear more than once in a prediction.
We tested OpenAI’s GPT-5.5, GPT-5.6 Luna, and GPT-6 Luna along with Anthropic’s Claude Haiku 5.5.
We set reasoning\_effort to medium for all four models and also tested GPT-5.6 Luna at xhigh, for a total of five configurations.
We based the zero-shot prompts on annotation guidelines and provided no example answers.

\subsection{Evaluation Metrics}
We compared the predicted and reference utensils element by element using exact matching, computed the F1 score for each evaluation instance, and reported their average (Macro-F1) for vessels and tools separately.
Duplicate labels were counted individually, and free-text labels were judged by the same criterion.
To evaluate vessel tracking, we reused the Product-source vessel predictions, which were listed in order of use.
We computed the F1 and exact match rates with and without regard to order.
Order-sensitive F1 (LCS-F1) used the longest common subsequence of the predicted and reference vessel sequences.
Its precision and recall were the length of this subsequence divided by the numbers of predicted and reference vessels, respectively, and their harmonic mean was averaged over all sources.
The difference between unordered F1 and LCS-F1 measured the effect of the order constraint.
Transition F1 compared the predicted and reference multisets of the ordered pairs of adjacent, distinct vessels.
We restricted this metric and its comparison with unordered F1 to sources with at least two reference vessels.
We also compared recall for explicit and implicit utensils.
A reference utensil was considered explicit if its name or dictionary alias matched all or part of the text, and implicit otherwise.
We searched the concatenated text of all steps for the Recipe task and only the relevant step for the other tasks.

\section{Dataset Construction}

\subsection{Annotation Procedure}
\begin{figure*}[t]
    \centering
    \includegraphics[width=0.8\linewidth]{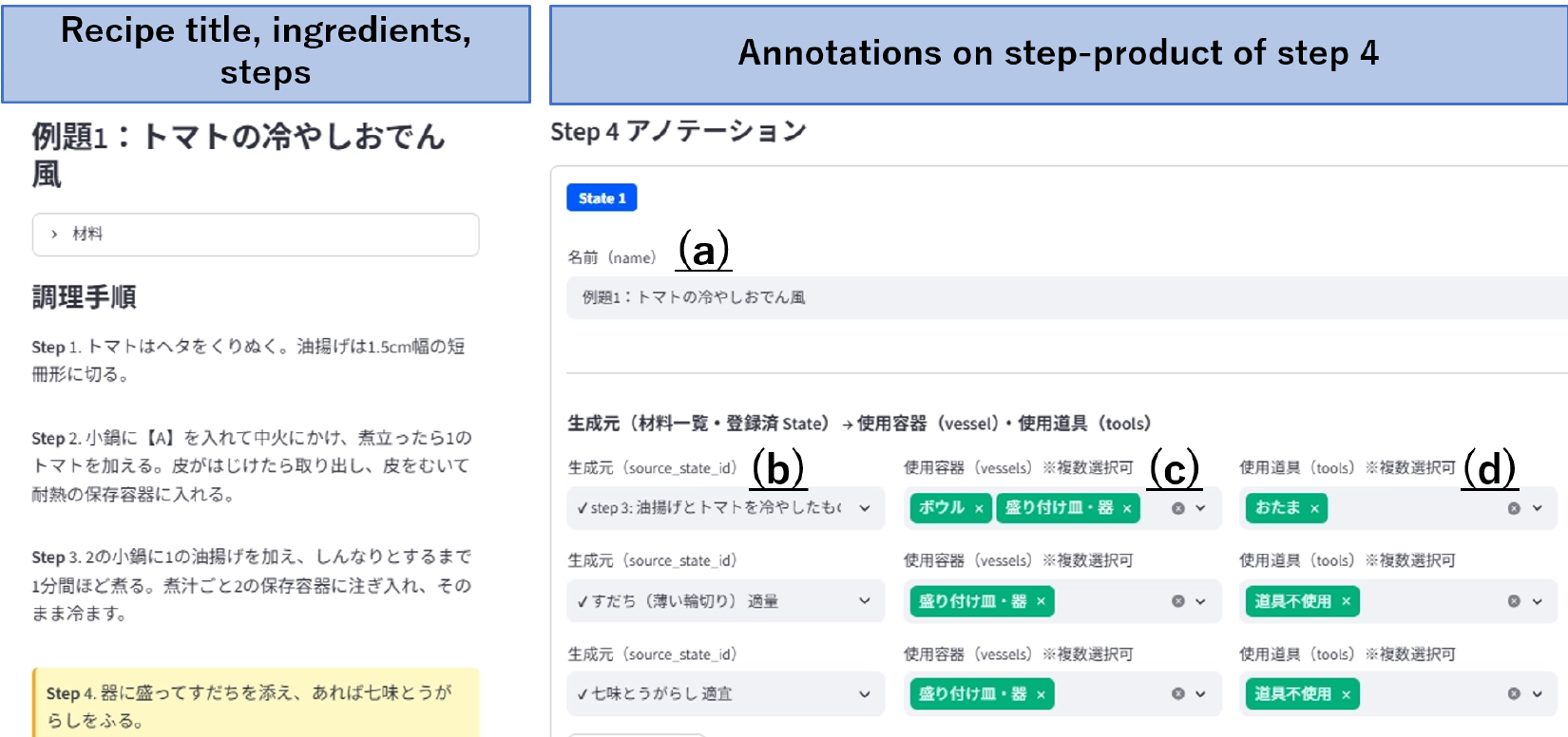}
    \caption{Annotation items in the annotation tool: (a) Step-product name, (b) sources, (c) vessels, and (d) tools.}
    \label{fig:annotation_tool}
\end{figure*}

We randomly used 100 recipes written by culinary professionals for the website “Minna no Kyou no Ryouri.”
Each output of a recipe step is called a step-product.
Each input is used to make it a source: either a listed ingredient or an earlier step-product.
For each step-product, the first author recorded four items (Fig.~\ref{fig:annotation_tool}).\\
(a) Name of the step-product (free text).\\
(b) Sources used to make it (selection).\\
(c) For each source, the vessels that hold it and come in direct or indirect contact with it (multiple selections allowed).\\
(d) For each source, the tools that touch it directly during preparation or transfer between vessels (selection).\\
For (c) and (d), we compiled a list of 41 utensil types grouped into vessels (e.g., bowls and frying pans) and tools (e.g., cooking chopsticks and ladles).
For some vessel types, we used instance numbers to distinguish individual vessels in the same recipe (e.g., “Bowl-2” and “Bowl-3”).
These additional labels and a “No tool” option brought the total to 48 choices.
If the list lacked a suitable utensil, the first author entered its name as free text.
Three reviewers (experienced cooks familiar with the annotation task) then reviewed the labels.
Each reviewer independently examined all labels for all 100 recipes and flagged a label if it conflicted with the recipe instructions or annotation guidelines or if they considered another utensil more appropriate.

\subsection{Annotation Results}
For items (c) and (d), one reviewer flagged 10.6\% (142) of the sources for vessels and 12.4\% (166) for tools, whereas the other two reviewers each flagged at most 1.0\% (14).
Given this variation, the first author assessed each flag individually without a majority vote.
In the sole conflict between reviewers, the first author chose the better-supported recommendation.
The first author revised the labels in response to 81\% (266 vessel and tool flags combined) of non-conflicting flags.
The remaining 19\% (61) lacked sufficient justification or conflicted with the guidelines.

\section{Experimental Results}
\subsection{Overall Inferring Evaluation}
\begin{figure*}[t]
    \centering
    \includegraphics[width=0.8\linewidth]{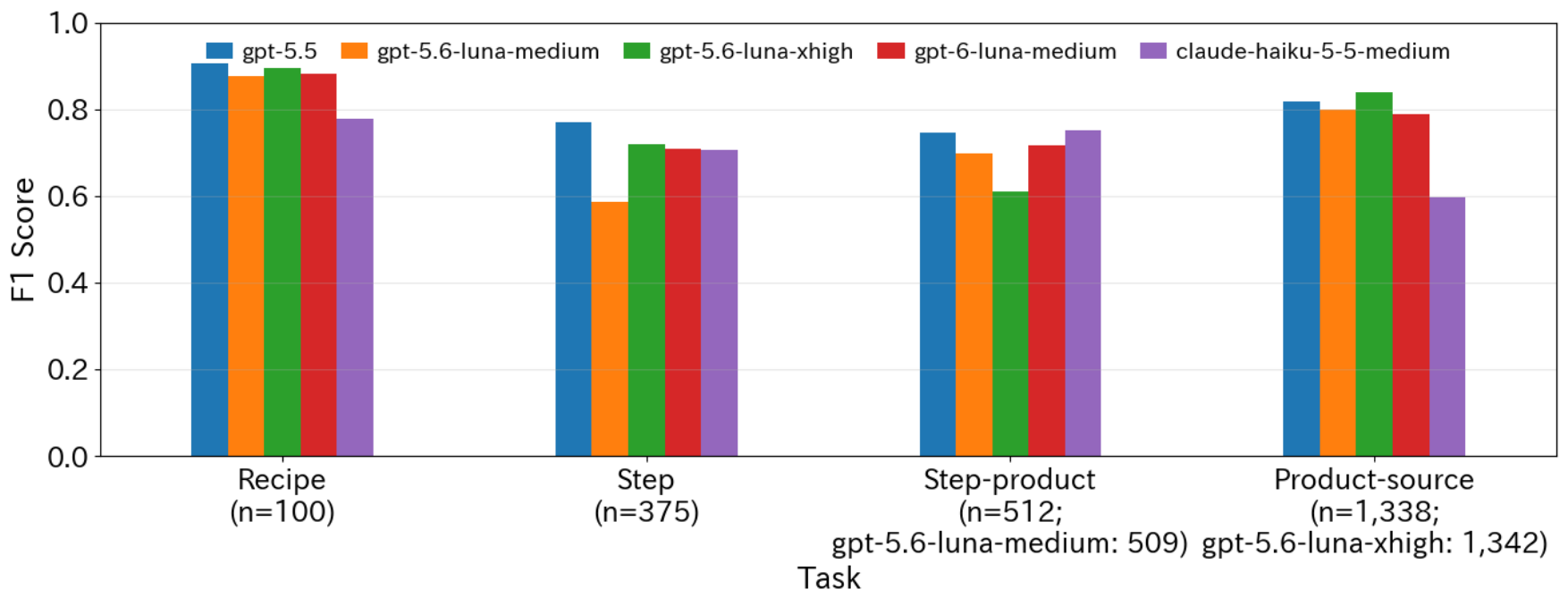}
    \caption{Comparison of Macro-F1 scores for vessels by task and model}
    \label{fig:f1_vessel}
\end{figure*}

\begin{figure*}[t]
    \centering
    \includegraphics[width=0.8\linewidth]{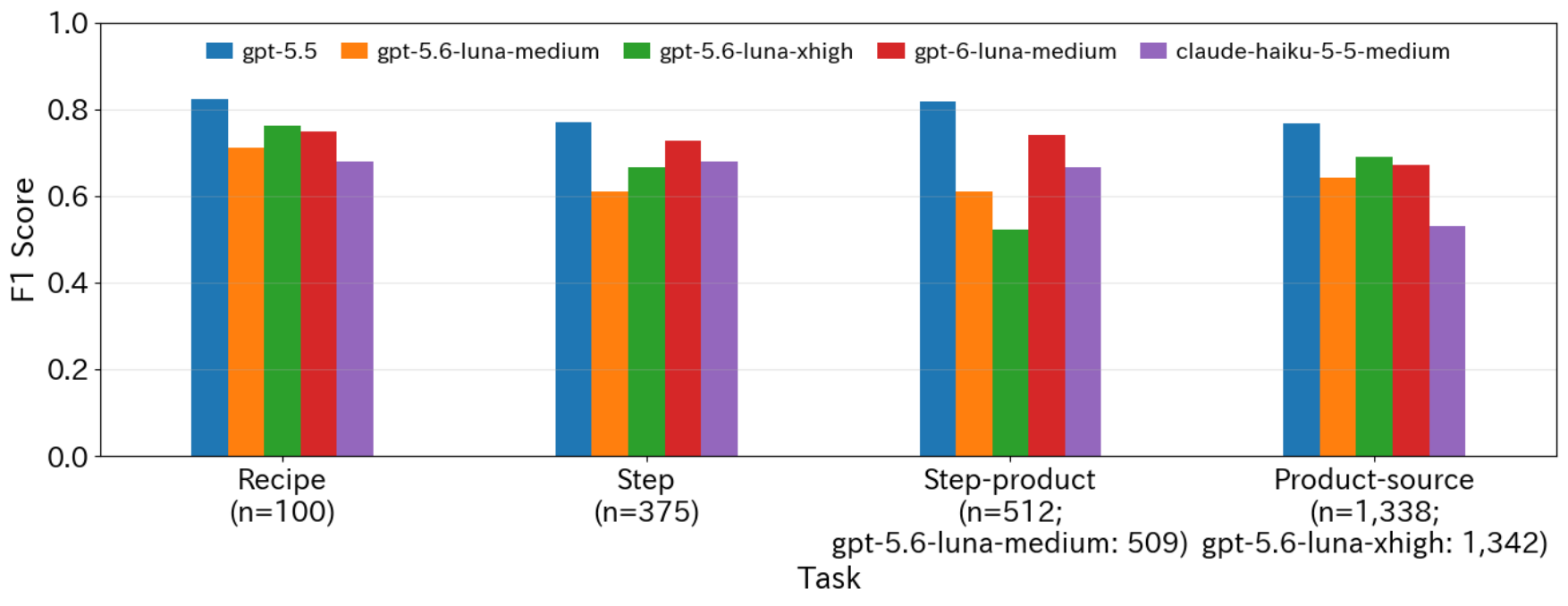}
    \caption{Comparison of Macro-F1 scores for tools by task and model}
    \label{fig:f1_tool}
\end{figure*}

Figs.~\ref{fig:f1_vessel} and \ref{fig:f1_tool} show the Macro-F1 scores for the vessel and tool inferences, respectively.
The evaluation covered 100 recipes, 375 steps, 512 step-products, and 1,338 product-source pairs, with two exceptions due to output errors.
In the Step-product task, GPT-5.6 Luna (medium) omitted steps 3–5 of one recipe, leaving 509 instances for evaluation.
For Product-source, GPT-5.6 Luna (xhigh) repeated a step, which we scored twice, yielding 1,342 pairs.
These differences limit direct comparisons between the models for the two tasks.
GPT-5.5 led in six of the eight combinations of task and utensil categories.
It scored 0.91 and 0.77 for vessels on the Recipe and Step tasks, respectively, and 0.77–0.82 for tools across all four tasks.
For GPT-5.6 Luna, Macro-F1 was 0.020–0.131 higher at xhigh than at medium for both categories on Recipe, Step, and Product-source.
For Step-product, both scores were lower at xhigh.
GPT-5.6 Luna (xhigh) also outperformed GPT-6 Luna (medium) in five of the eight comparisons.
Only GPT-5.6 Luna was tested under both effort settings, and its advantage at xhigh depended on the task.
Claude Haiku 5.5 achieved the highest vessel score on the Step-product task (0.75) but the lowest scores for both vessels (0.60) and tools (0.53) on the Product-source task.
The best vessel score fell from 0.91 on Recipe to 0.77 on Step and 0.75 on Step-product, then rose to 0.84 on Product-source.
For tools, GPT-5.5 led on both Step and Step-product, with scores of approximately 0.77 and 0.82, respectively.
Thus, the best score did not decrease monotonically with finer granularity in either category.


\subsection{Vessel Position-Tracking and Implicit Utensils}
\begin{figure*}[t]
    \centering
    \includegraphics[width=0.9\linewidth]{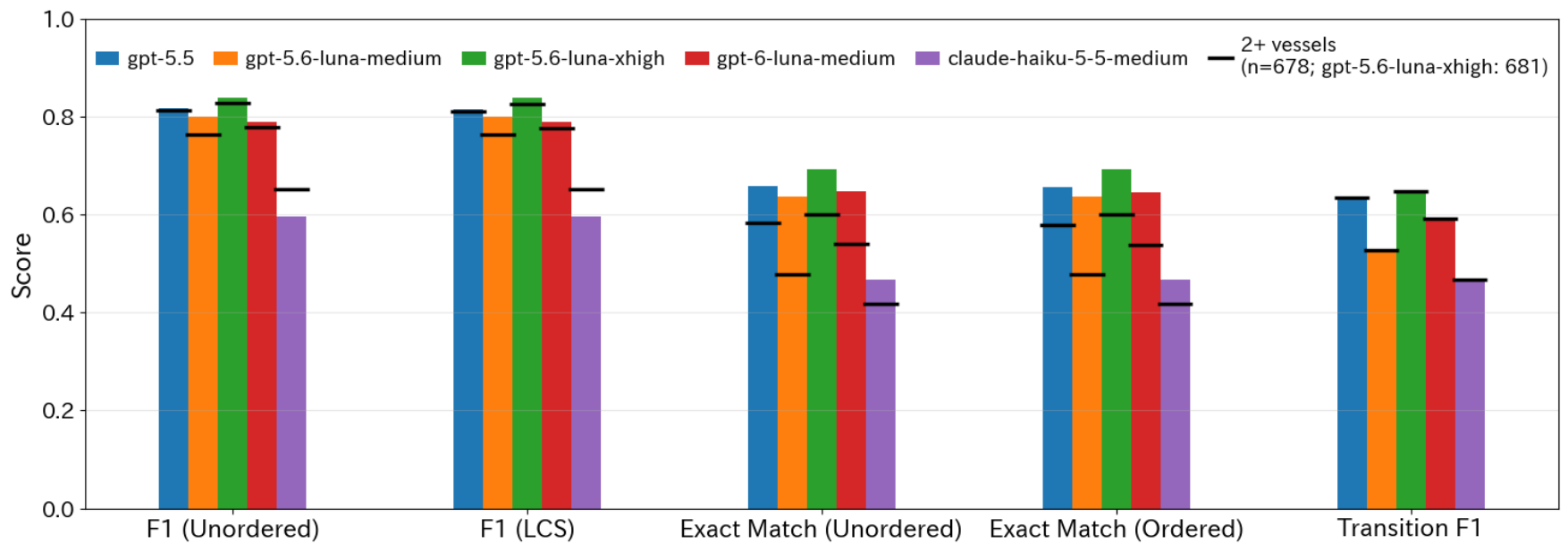}
    \caption{Vessel tracking scores (n=1,338; gpt-5.6-luna-xhigh: 1,342). All scores were macro-averaged over source states. Black lines show scores averaged over only the Product-source task with two or more ground-truth vessels, which is the set on which Transition F1 was defined.}
    \label{fig:vessel_tracking}
\end{figure*}

\begin{figure*}[t]
    \centering
    \includegraphics[width=0.9\linewidth]{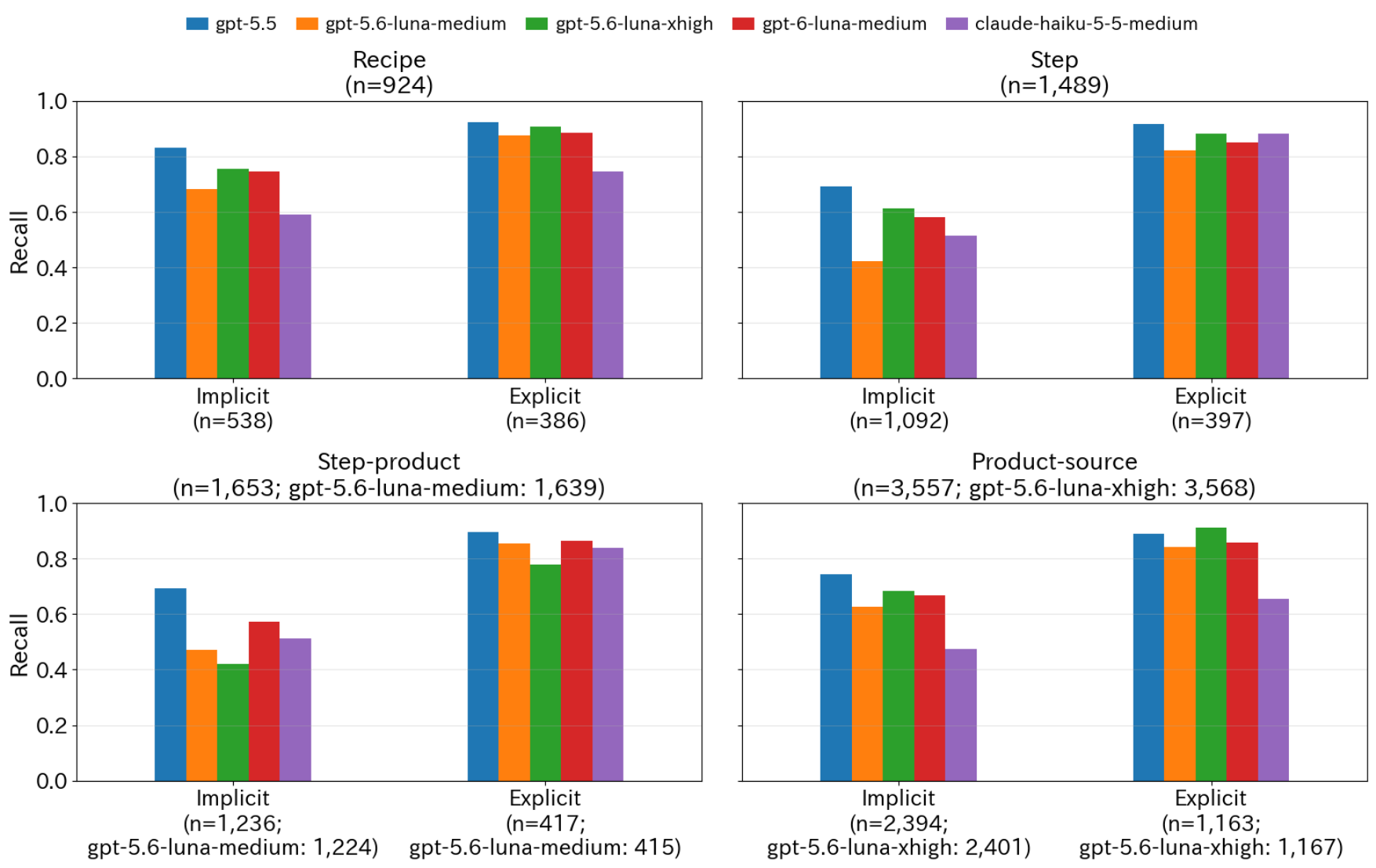}
    \caption{Comparison of recall for utensils explicitly and implicitly mentioned in the steps.}
    \label{fig:recall_explicit_or_not}
\end{figure*}

Fig.~\ref{fig:vessel_tracking} shows the vessel-tracking results for the Product-source task.
Unordered F1 and LCS-F1 differed by at most 0.002 (GPT-5.5), indicating little effect of order on the mean F1 score.
Among sources with at least two reference vessels, transition F1 was 0.18–0.24 lower than unordered F1.
Omitting an intermediate vessel or assigning it the wrong instance number can disrupt both the incoming and outgoing transitions, which may partly explain this gap.
Fig.~\ref{fig:recall_explicit_or_not} shows a comparison of recall for explicit and implicit utensils.
For every model configuration and task, recall was lower for implicit than for explicit utensils.
The gap was the smallest for Recipe for all five configurations and particularly large for Step for GPT-5.6 Luna (medium).
The scope of the text used to identify explicit mentions also differed between Recipe and the other tasks.


With only one run per configuration and task, we could not separate the performance differences from the run-to-run variability. 
Repeated runs are needed to assess the stability of the comparisons.

\section{Error Analysis}
\begin{figure}[t]
    \centering
    \includegraphics[width=\linewidth]{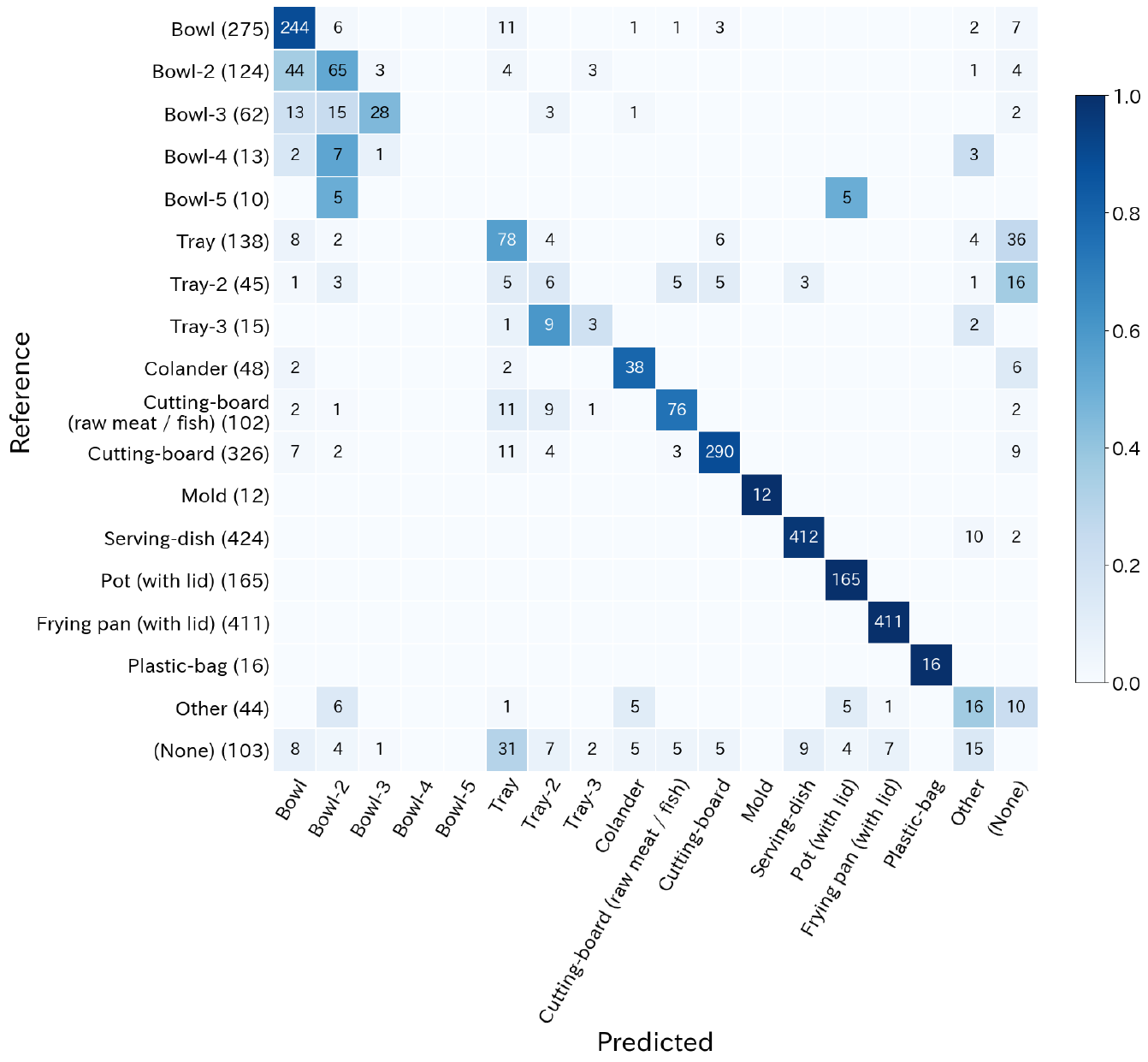}
    \caption{Vessels confusion matrix (gpt-5.6-luna-xhigh). Labels occurring fewer than 10 times in total across reference and predicted labels were merged into``Other". The ``(None)" column indicates missed labels, and the ``(None)" row indicates extra predictions.}
    \label{fig:cm_vessel}
\end{figure}

\begin{figure}[t]
    \centering
    \includegraphics[width=\linewidth]{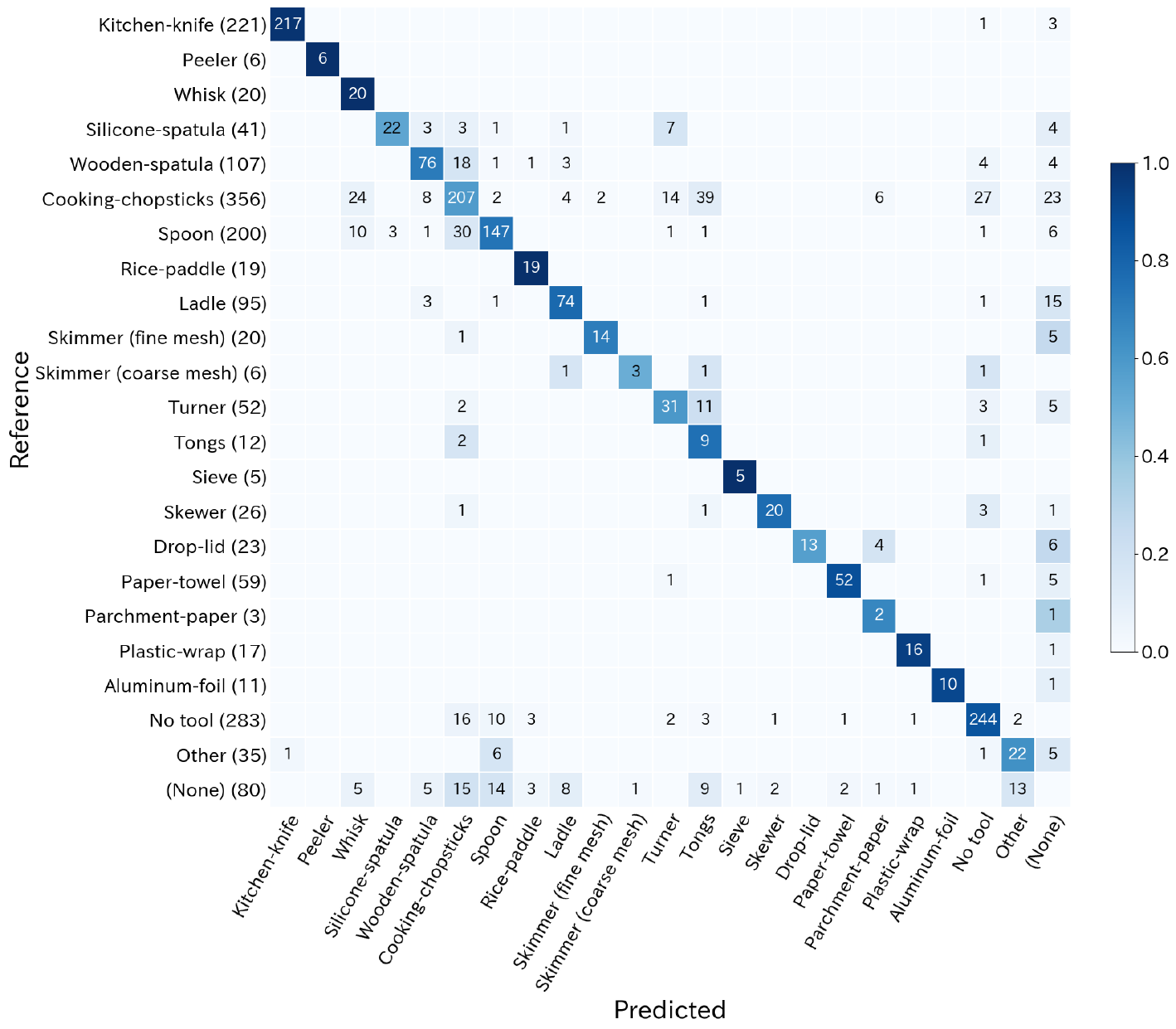}
    \caption{Tools confusion matrix (gpt-5.5). Labels occurring fewer than 10 times in total across reference and predicted labels were merged into ``Other". The ``(None)" column indicates missed labels, and the ``(None)" row indicates extra predictions.}
    \label{fig:cm_tool}
\end{figure}

Aggregate metrics, such as Macro-F1, cannot distinguish whether an error reflects an inference failure or the selection of a valid alternative.
Therefore, we analyzed the errors in the Product-source task, which had the finest granularity, made by the best-performing models for vessels and tools: GPT-5.6 Luna (xhigh) and GPT-5.5, respectively.
Figs.~\ref{fig:cm_vessel} and~\ref{fig:cm_tool} show the respective confusion matrices.
Cell shading shows the proportions within each reference row, and the numbers indicate the counts.
For each source, we first matched identical labels, including instance numbers, and then paired the remaining labels in order of appearance.
The diagonal shows exact matches except in the pooled “Other” category, which can include mismatches.
The “(None)” row records extra predictions, and the “(None)” column records missed labels.
The separate label “No tool” indicates that the action requires no tool.
GPT-5.6 Luna (xhigh) matched all 165 pot labels and 411 frying-pan labels.
It often confused instances of bowls and trays, predicting “Bowl” for 44 of 124 “Bowl-2” labels.
GPT-5.5 matched 217 of 221 kitchen-knife labels and all 20 whisk labels, but made more errors on spatulas and cooking chopsticks.
For example, GPT-5.5 matched 207 of the 356 reference labels for cooking chopsticks.
For actions such as grasping and mixing, it sometimes predicted tongs, whisks, and turners instead.
Manual inspection revealed plausible alternatives and clear errors in both categories.
A single reference captures only one of several potentially valid choices.
For GPT-5.6 Luna (xhigh), the vessel Macro-F1 score increased from 0.839 to 0.897 when the instance numbers were ignored.
Bowls, trays, cutting boards, and heat-resistant dishes can serve similar purposes when holding ingredients temporarily.
When these four vessel types were further grouped, Macro-F1 reached 0.929.
The recall gap between the explicit and implicit vessels narrowed from 0.157 to 0.086, a reduction of approximately 45\%.
Strict matching against a single reference (Figs.~\ref{fig:f1_vessel}, and~\ref{fig:f1_tool}) may therefore underestimate the frequency with which the models select a suitable utensil.
An evaluation that allows for alternatives should consider how each utensil is used.


\section{Conclusion}
We annotated 100 recipes and evaluated four LLMs.
Across the four levels of granularity, the best Macro-F1 scores ranged from 0.75 to 0.91 for vessels and from 0.77 to 0.82 for tools.
The best scores for both categories peaked on Recipe but did not decline monotonically as granularity increased.
Accounting for vessel order changed the mean F1 by at most 0.002, but transition F1 was 0.18–0.24 below unordered F1 on the subset with multiple vessels.
For all four tasks, every configuration exhibited a lower recall for implicit utensils than for explicit utensils.
Manual inspection revealed that some predictions counted as errors were plausible alternatives.
Therefore, matching against a single reference may underestimate how often the LLMs choose suitable utensils. 
In future work, we will repeat these experiments to assess run-to-run variability and test whether LLMs can select suitable alternatives when utensil availability is limited.

\section*{Acknowledgments}
This work was supported by JSPS KAKENHI Grant Number JP25K22140.

\bibliographystyle{IEEEtran}
\begingroup
\let\em\upshape
\bibliography{reference}
\endgroup

\end{document}